\documentclass{article}

\usepackage[dblblindworkshop,final]{neurips_2026}
\workshoptitle{Who Verifies the Agents? Toward Reliable Agent Development}

\usepackage[utf8]{inputenc}
\usepackage[T1]{fontenc}
\usepackage{url}
\usepackage{booktabs}
\usepackage{amsfonts}
\usepackage{amsmath}
\usepackage{nicefrac}
\usepackage{microtype}
\usepackage{xcolor}
\usepackage{graphicx}
\usepackage{comment}
\usepackage{tikz}
\usetikzlibrary{arrows.meta,positioning,fit,calc}
\usepackage{enumitem}
\usepackage[hidelinks]{hyperref}

\title{Where Does the Error Live?\\A Three-Level Framework for Evaluating Multi-Agent Workflows in Production}

\author{%
  Ahmed Elmokashfi \\
  Amazon Web Services \\
  \texttt{rahelmok@amazon.com} \\
  \And
  Stefano Costanzo \\
  Amazon Web Services \\
  \texttt{stefcos@amazon.com} \\
}

\begin{document}

\maketitle

\begin{abstract}
Agents that recommend under uncertainty---in medical triage, incident response, security operations---produce outputs whose correctness is revealed only when a human resolves the case. We present a three-level evaluation framework that exploits this structure: resolution records, generated as a byproduct of normal operations, serve as free ground truth requiring no labeling effort. Deployed on a large infrastructure diagnostic workflow, which comprises more than 90 steps and 70 individual agents, processing hundreds of incidents weekly, the framework operates at three granularities. Level~1 scores recommendations against resolutions and, firing on every case closure, turns quality into a time series that distinguishes interventions extending system reach from those sharpening specificity. Level~2 localizes failures within the agent graph via causal-graph alignment: an LLM-driven, anti-anchored procedure reconstructs the resolution's causal chain independently and traces misalignment to an originating agent, classifying errors into Knowledge, Reach, Attention, and Plumbing. Attention failures (evidence available but unused) form the majority of classified cases, suggesting that remediation should prioritize synthesis logic over knowledge or tooling---though we show this estimate carries only moderate inter-verifier agreement. Level~3 verifies reasoning trajectories against safety rules before the system acts; our central result there is a measurement, that LLM extraction non-determinism ($\pm$0.10 F1 across draws) is the dominant source of verifier instability, together with an architecture---a deterministic classifier ($\pm$0.005 variance) that sidesteps it. Across all three levels, agreement degrades as the question becomes more localized ($\kappa$=0.631 on coarse verdicts to 0.431 on failure class), establishing that evaluation instruments require the same stability engineering as the systems they assess.
\end{abstract}

\section{Introduction}
\label{sec:intro}

AI agents are increasingly deployed as compositions---DAGs of sub-agents that parse, plan, execute, and synthesize in parallel. When such systems produce recommendations under uncertainty, evaluation faces a structural problem: ground truth arrives only after a human resolves the case, the output is a structured plan rather than a single answer, and a failure at one node may propagate silently through the graph. Existing benchmarks (GAIA~\citep{gaia}, AgentBench~\citep{agentbench}, SWE-bench~\citep{swebench}) sidestep these problems by treating agents as monolithic and providing pre-defined answers. Production systems have neither luxury.

We present a three-level framework that makes multi-agent evaluation actionable at each granularity, deployed on a large infrastructure diagnostic workflow, which comprises more than 90 steps and 70 individual agents, processing hundreds of incidents weekly. The framework applies wherever an agent recommends before an outcome is documented---medical triage (agent suggests workup; discharge summary reveals diagnosis), DevOps incident response (agent proposes root cause; postmortem documents what happened), security operations (agent classifies threat; analyst confirms true or false positive). In each case, the resolution record is a byproduct of normal operations that becomes retroactive ground truth at no labeling cost.

We decompose evaluation into three levels:

\begin{description}[leftmargin=0pt,labelindent=0pt,itemsep=0.2em]
\item[Level 1: End-to-End Scoring.] Score each recommendation against the eventual resolution. Because evaluation fires on every resolution event, quality becomes a time series that distinguishes different intervention types without maintaining a curated benchmark.

\item[Level 2: Per-Agent Attribution.] When the score is low, localize the failure within the DAG via causal-graph alignment. An independently-reconstructed resolution graph is compared against the system's reasoning graph to identify the originating agent and failure category.

\item[Level 3: Trajectory Verification.] Before the system acts, check its reasoning against safety rules. A deterministic classifier detects flawed trajectories (F1~0.853, $\pm$0.005) without the instability of LLM-based verification ($\pm$0.10 F1).
\end{description}

Each level delivers actionable results. Level~1 separated two interventions that a single summary statistic would conflate. Level~2 localized the majority of failures to Attention (evidence available but unused)---pointing remediation toward synthesis prompts rather than knowledge or tooling. Level~3 provides a stable guardrail at 240ms per trajectory. Along the way, we characterize the reliability of each level: evaluation instruments are themselves non-deterministic, and their agreement degrades from $\kappa$=0.631 (coarse verdicts) to 0.431 (failure class) as the question becomes more localized.

\textbf{Contributions.} (1)~A three-level framework deployed in production, demonstrating that compositional agent systems can be evaluated at multiple granularities using resolution records as free ground truth. (2)~An LLM-driven, anti-anchored per-agent attribution procedure via causal-graph alignment over 254 executions, with a four-category failure taxonomy that routes each failure to a remediation owner, reported together with its inter-verifier reliability. (3)~A deterministic trajectory verifier, and the measurement motivating it, that LLM extraction non-determinism---not the rules or the solver---is the dominant source of verifier instability. (4)~Reliability characterization at each level, with validated negative results and design prescriptions.

\section{Related Work}
\label{sec:related}
\paragraph{Agent evaluation benchmarks.}
GAIA~\cite{gaia}, AgentBench~\cite{agentbench}, SWE-bench~\cite{swebench}, and WebArena measure end-to-end task success without decomposing below the system level; OpenAI retired SWE-bench Verified in 2026 due to saturation~\cite{openai2026swebench}. \cite{unified2026framework} argue evaluation must account for component instantiation but survey no sub-system attribution method. Closest to our production setting, ITBench~\cite{jha2025itbench} evaluates agents on real-world IT-automation tasks across SRE, FinOps, and CISO domains, but scores task completion end-to-end rather than localizing failures within a compositional agent graph. Our framework instead decomposes evaluation across three granularities, and we return to ITBench as the natural open-benchmark path to validating that decomposition beyond a single deployment (\S\ref{sec:discussion}).

\paragraph{Scoring and judging.}
LLM-as-a-Judge~\cite{zheng2023judging} is standard, but \cite{landesberg2025calibrated} show uncalibrated proxies can invert rankings, and Agent-as-a-Judge~\cite{zhuge2025agentjudge} improves on it by inspecting intermediate artifacts. \cite{multiturn2025survey} survey multi-turn evaluation but do not address compositional DAGs. We score against ground-truth resolutions rather than reference answers, and localize where a compositional failure originates rather than only whether it occurred.

\paragraph{Process reward models.}
The relative merits of outcome- versus process-level supervision for LLM reasoning remain debated~\cite{prout}; AgentPRM~\cite{zhang2025agentprm} and MASPRM~\cite{yazdani2025masprm} extend step-level reward modeling to agents. Our Level~3 shares the step-level intuition but separates deterministic detection from symbolic explanation, specifically to contain the extraction variance that reward-model approaches inherit.

\paragraph{Neuro-symbolic verification.}
FormalJudge~\cite{zhou2026formaljudge} verifies facts via SMT solvers and NSVIF~\cite{su2025nsvif} formulates verification as constraint satisfaction. We extend this literature by quantifying the neural extraction layer's non-determinism ($\pm$0.10 F1) and showing a deterministic classifier reduces variance roughly 20$\times$.

\paragraph{LLM non-determinism.}
\cite{zatuchin2026noise} decompose output noise via variance components and \cite{yuan2025understandingmitigatingnumericalsources} show numerical/hardware sources perturb outputs even at temperature zero. We contribute the first measurement of this variance specific to trajectory verification.

\paragraph{Per-agent attribution.}
CAR~\cite{jaineet2026car} applies do-operations to agent causal models; CHIEF~\cite{wang2026chief} builds hierarchical causal graphs; CCPO~\cite{li2026ccpo} and \cite{li2026counterfactualshapley} address credit assignment. Unlike these cooperative-reward settings, our agents have distinct heterogeneous roles (parser, enricher, planner, executor, synthesizer), and we localize failures by aligning against an independently-reconstructed resolution rather than by replaying a shared reward.
\section{System Under Test}
\label{sec:system}

We evaluate a production diagnostic system for infrastructure operations. On ticket creation, it gathers telemetry, correlates signals, and posts analysis---typically before an engineer engages.

The system comprises over 70 agents in 7 waves: (1)~parsing, (2)~enrichment (KB, topology, impact), (3)~planning per telemetry domain, (4)~early posting, (5)~execution against 100+ tools, (6)~synthesis, (7)~output formatting. Two tracks run in parallel: a Runbook track following codified procedures and a Gap-Analysis track exploring beyond them.

Three properties make evaluation hard. Agent prompts are thin ($\sim$20 lines); domain knowledge is fetched at runtime, so failures can be in knowledge sources rather than agent logic. Parallel tracks must be scored individually and in composition. Tool selection is itself evaluable: the right tool with wrong parameters fails differently from the wrong tool entirely.

\section{Level 1: End-to-End Evaluation}
\label{sec:level1}

\subsection{Resolution-Triggered Scoring}

Evaluation fires when a ticket is resolved. An evaluator agent retrieves the ticket history, locates the system's recommendation, and scores it against the engineer's resolution. Eligibility gates exclude tickets without substantive human comments or without a system recommendation; over the 14-week window these gates admit roughly one-third of resolved tickets, the remainder being auto-closed, duplicate, or lacking a documented diagnosis. The admitted set is therefore biased toward incidents that drew genuine human investigation---which is the population we care about for this measurement, but means absolute rates should not be read as system-wide coverage.

\paragraph{A note on ground-truth independence.} Because the system posts before an engineer typically engages, a resolution could in principle anchor on the system's recommendation and inflate absolute scores. We mitigate this by scoring against the actions the engineer actually took and the final resolution state---not narrative text that could echo the system---and by gating out resolutions that restate the recommendation without corroborating action. The time-series analysis (\S\ref{sec:timeseries}) is further robust to a \emph{constant} anchoring bias, since it reads changes across dated interventions rather than absolute levels. A fully anchoring-free measurement would require resolutions written without sight of the system output, which our deployment does not isolate; we flag this in \S\ref{sec:limitations}.

Quality is scored 0--10 against the resolution (Table~\ref{tab:quality}). When scores fall below 7, the evaluator emits structured gap analysis naming missing insights and tools---routing directly to remediation owners.

\begin{table}[t]
\centering\small
\begin{tabular}{cl}
\toprule
\textbf{Score} & \textbf{Criteria} \\
\midrule
9--10 & Correct root cause, specific mitigations matching resolution \\
7--8 & Correct area, specific steps, minor gaps \\
5--6 & Right direction, missing important details \\
3--4 & Correct general area but vague or partially wrong \\
1--2 & Minimally relevant \\
0 & Wrong region/device/problem type \\
\bottomrule
\end{tabular}
\caption{Quality scoring rubric.}
\label{tab:quality}
\end{table}

\subsection{Quality as a Time Series}
\label{sec:timeseries}

\begin{figure}[t]
  \centering
  \includegraphics[height=1.45in]{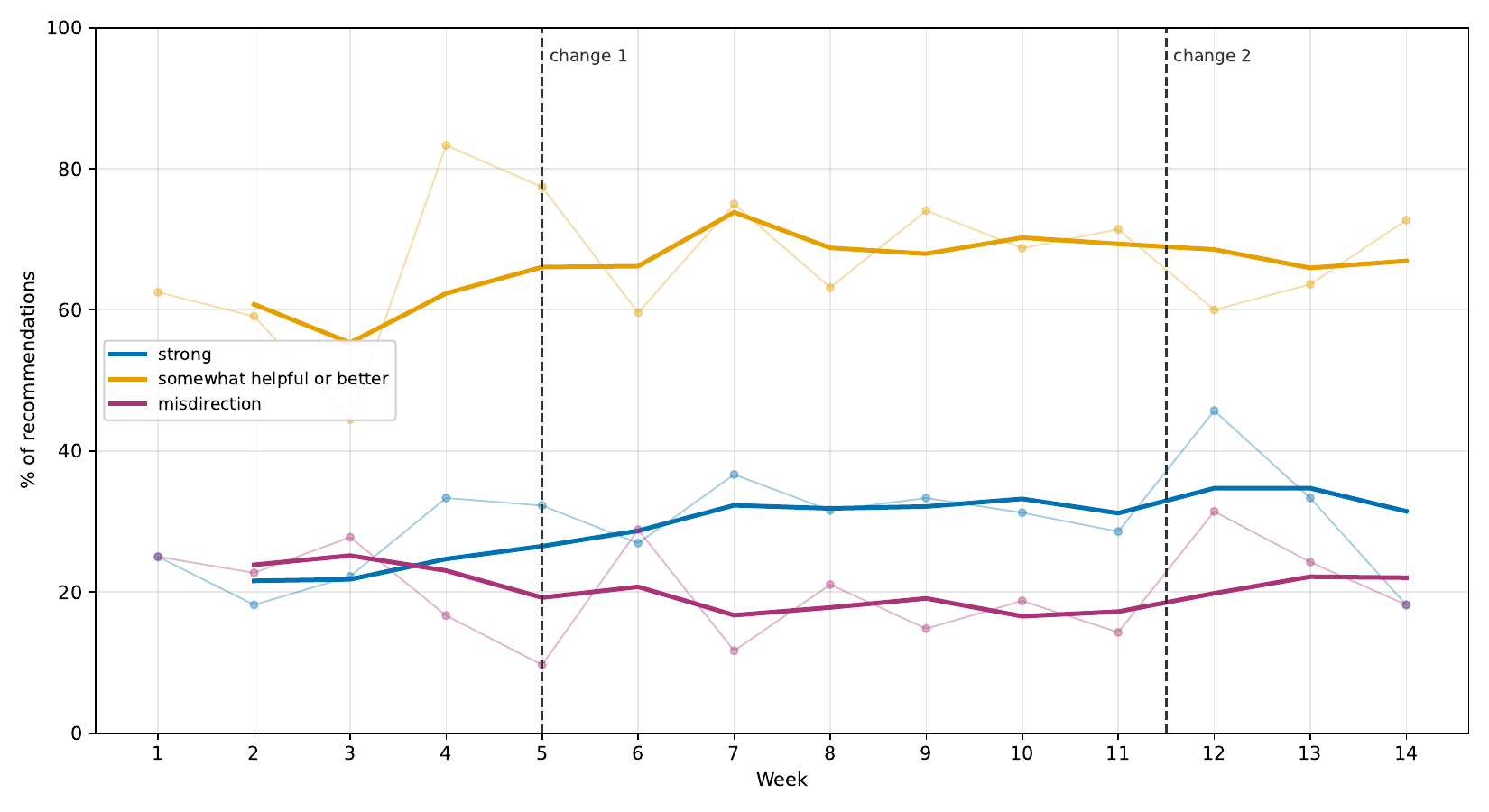}
  \caption{Weekly quality-score rates over 14 weeks ($n$=408), for the three bands tracked in the text: $\geq$8 (specific and actionable), $\geq$6 (directionally correct), and $\leq$4 (misdirection). Thin lines are per-week rates; bold lines are a 4-week rolling mean. Dashed verticals mark the two dated interventions discussed below (Change~1: extended tool reach; Change~2: domain grounding).}
  \label{fig:quality-by-week}
\end{figure}

Figure~\ref{fig:quality-by-week} plots weekly rates over 14 weeks ($n$=408). We track three cuts: $\geq$8 (specific and actionable), $\geq$6 (directionally correct), and $\leq$4 (misdirection). Over the window these stand at 31.4\%, 66.7\%, and 20.3\%.

Two interventions produce distinct, predictable signatures:

\textbf{Change~1 (extended reach):} Adding diagnostic tools lifts the floor---misdirection drops from 23.9\% to 16.6\% as previously-unobservable incidents move from the 3--4 band into the 5--6 band. The $\geq$6 rate plateaus in the high sixties: once tool coverage saturates common incident types, further reach has nothing to convert.

\textbf{Change~2 (added specificity):} Grounding in domain-specific data evacuates the middle of the distribution in \emph{both} directions. The 5--7 band contracts by 14.4pp ($p$=0.022); mass moves to $\geq$8 (+6.6pp) and to $\leq$4 (+7.7pp). The mechanism: grounding makes recommendations more specific unconditionally, but the data covers the incident space unevenly---where it applies, hedged outputs become actionable; where it does not, previously-cautious outputs become confidently wrong. 
As the detailed results in Table~\ref{tab:redistribution} show, the $\geq$9 band is unchanged, confirming that grounding supplies specificity but not root-cause correctness. Two design lessons follow: (1)~a single summary statistic would make these interventions indistinguishable; tracking the distribution separates them; (2)~reach interventions compress the lower tail while specificity interventions widen the distribution at both ends.

\begin{table}[t]
\centering\small
\begin{tabular}{lrrr}
\toprule
\textbf{Band} & \textbf{Before} & \textbf{After} & $\boldsymbol{\Delta}$ \\
\midrule
Root cause identified ($\geq 9$) & 17.0\% & 15.2\% & $-1.8$ \\
Specific and actionable ($\geq 8$) & 30.1\% & 36.7\% & $+6.6$ \\
Middle ($5$--$7$) & 51.1\% & 36.7\% & $-14.4$ \\
Misdirection ($\leq 4$) & 18.8\% & 26.6\% & $+7.7$ \\
\bottomrule
\end{tabular}
\caption{Score redistribution across change~2 ($n$=329 before, $n$=79 after). The middle contracts significantly ($p$=0.022); mass moves to both tails.}
\label{tab:redistribution}
\end{table}

\section{Level 2: Per-Agent Attribution}
\label{sec:level2}

End-to-end scoring identifies \emph{that} the system failed; attribution identifies \emph{where}. A flawed conclusion may originate in knowledge retrieval, planning, execution, or synthesis---and propagate through multiple agents before surfacing.

\subsection{Method: Causal Graph Alignment}

The procedure operates on one workflow execution and its resolved incident. It is executed by an \emph{attribution agent}---an LLM prompted to follow the four phases below---not by human review or deterministic string matching; the only deterministic inputs are the system's own execution trace (agent outputs and their declared dependency edges) and the raw incident record. Its defining discipline is \textbf{commit-before-comparison}: the agent reconstructs the resolution and commits a verdict before it is allowed to read any prior evaluation or the system's own recommendation, so its judgement cannot anchor on the artifact it is judging.

\begin{figure}[t]
\centering
\begin{tikzpicture}[
    node distance=0.8cm and 1.6cm,
    phase/.style={rectangle, draw, rounded corners, minimum width=2.6cm, minimum height=0.6cm, font=\small, fill=blue!8},
    output/.style={rectangle, draw, rounded corners, minimum width=2.6cm, minimum height=0.6cm, font=\small, fill=green!8},
    arrow/.style={-{Stealth[length=2mm]}, thick},
    label/.style={font=\scriptsize, text=black!70}
]
\node[phase] (p1) {Reconstruct};
\node[phase, right=of p1] (p2) {Extract Graphs};
\node[phase, right=of p2] (p3) {Align};
\node[output, below=1cm of p3] (p4) {Localize (K/P/E/C)};
\draw[arrow] (p1) -- (p2) node[midway, above, label] {resolution graph};
\draw[arrow] (p2) -- (p3) node[midway, above, label] {system graph};
\draw[arrow] (p3) -- (p4) node[midway, right, label] {misaligned?};
\node[below=0.2cm of p1, font=\scriptsize, text=red!60!black, align=center] {commit before\\comparison};
\end{tikzpicture}
\caption{The four-phase attribution procedure, executed by an LLM agent. The agent reconstructs the resolution's causal chain and commits a verdict (Phase~1) before reading the system's recommendation; anti-anchoring prevents the judgement from inheriting the error it is meant to detect.}
\label{fig:attribution_method}
\end{figure}
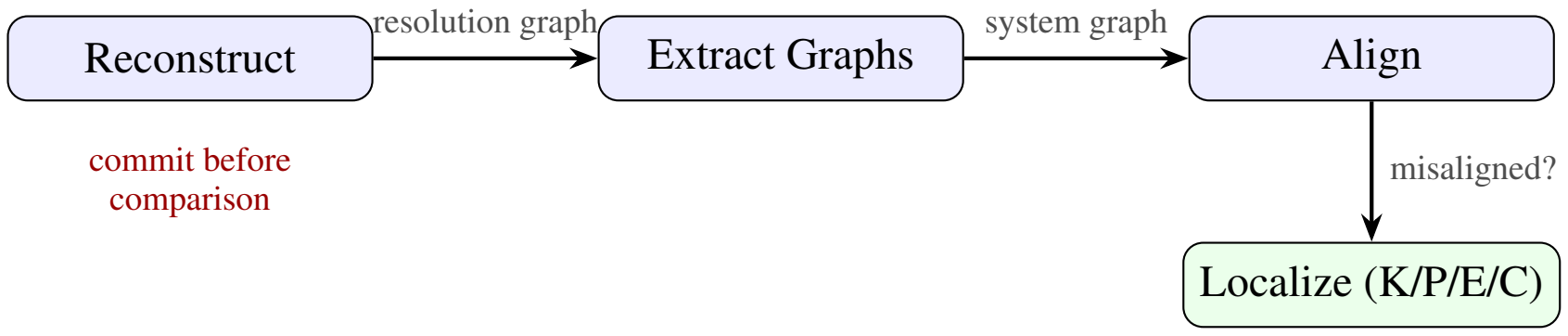

\textbf{Phase 1 (Reconstruct):} From the incident record alone---the engineer's own correspondence, telemetry attached to the ticket, and the final resolution note, but \emph{not} the system's output---the agent establishes the root cause, the decisive observation, and the path operators took to reach it. Cases with no documented diagnosis (auto-closed, duplicate, or deferred to a parent ticket) are marked \emph{not assessable} and excluded, since there is no ground truth to align against.

\textbf{Phase 2 (Extract):} Build two graphs. The \emph{resolution graph}: nodes are observations tagged by instrument and time; one node is marked decisive. The \emph{system graph}: nodes are agent outputs; edges are declared dependencies (structural) and citation edges (which outputs the downstream agent actually used).

\textbf{Phase 3 (Align):} Match on \emph{what was established}, not which tool established it. Key questions: is the decisive node present in the system graph? Does a citation path connect it to the conclusion? Do the conclusions assert the same causal direction?

\textbf{Phase 4 (Localize):} For a misaligned case, trace the decisive observation backward through the pipeline and stop at the \emph{first} position where it was lost. Four positions are possible:
\textbf{K}~(Knowledge)---the mechanism was absent from the retrieved artifacts, so no downstream agent could have known it;
\textbf{P}~(Planning)---the knowledge was available but no planner requested the evidence;
\textbf{E}~(Execution)---a planner requested it but the executor failed to obtain it;
\textbf{C}~(Conclusion)---the evidence was obtained but synthesis dropped it or used it in the wrong causal role.
Attribution targets this \emph{originating} position, not the last agent to touch the output; the ordering K\,$\rightarrow$\,P\,$\rightarrow$\,E\,$\rightarrow$\,C makes the choice deterministic once the loss point is identified.

\paragraph{From positions to classes.} The four positions collapse into four classes by \emph{remediation owner}. K is a \emph{Knowledge} failure (fix the knowledge base). P or C is an \emph{Attention} failure---reachable evidence was not requested (P) or not used (C)---owned by the agent prompts. E splits by cause: a missing \emph{capability} (no tool can obtain the fact, or the input was unparsed) is a \emph{Reach} failure owned by tooling, while a \emph{fault} (error, timeout, skipped step) is a \emph{Plumbing} failure owned by infrastructure. This is why a ``failure in the knowledge source'' (\S\ref{sec:system}) is attributed to Knowledge, not to the retrieval agent: the taxonomy separates a silent knowledge base from an agent that failed to consult it.

\subsection{Failure Distribution}

Of the 254 attributed executions, 82 were rated aligned or not-assessable and 172 were misaligned; Table~\ref{tab:class_distribution} gives the failure-class distribution over those 172, as judged by the two-agent (anti-anchored) form. The split is dominated by Attention, but the point estimates should be read against the moderate inter-verifier agreement on failure class reported in \S\ref{sec:stability} ($\kappa$=0.431): the ranking of classes is stable, the exact shares are not.

\begin{table}[t]
\centering\small
\begin{tabular}{lrl}
\toprule
\textbf{Class} & \textbf{Count (share)} & \textbf{Implication} \\
\midrule
Attention (P/C) & 117 (68\%) & Fix prompts/synthesis \\
Reach (K/E) & 39 (23\%) & Add tools or fix parsing \\
Plumbing (E) & 15 (9\%) & Fix infrastructure \\
Knowledge (K) & 1 (1\%) & Expand knowledge base \\
\bottomrule
\end{tabular}
\caption{Failure-class distribution over the 172 misaligned cases (of 254 attributed; two-agent form). Attention dominates: evidence was available but not connected to conclusions. Shares carry the moderate failure-class agreement of Table~\ref{tab:attribution_agreement}, so we treat the class \emph{ranking}, not the exact percentages, as the finding.}
\label{tab:class_distribution}
\vspace{-2em}
\end{table}

The qualitative implication is robust to this uncertainty: Attention and Reach together account for the large majority of failures under either orchestration form, so the primary remediation levers are agent prompts and tooling---not the knowledge base, which originates at most a handful of failures. We did not perform human adjudication of the class labels; validating the exact split would require it, and we flag this in \S\ref{sec:limitations}.

\subsection{Attribution Stability}
\label{sec:stability}

We deployed the methodology in two orchestration forms over all 254 attributed executions (single-agent vs.\ structurally anti-anchored two-agent workflow) and measured inter-verifier agreement:

\begin{table}[t]
\centering\small
\begin{tabular}{lccc}
\toprule
\textbf{Question (increasing locality)} & \textbf{Raw agr.} & \textbf{$\kappa$} & \textbf{Landis-Koch} \\
\midrule
Alignment rating (5-way) & 75.6\% & 0.631 & substantial \\
Causal direction (binary) & 69.3\% & 0.507 & moderate \\
Failure class (K/R/A/P) & 70.9\% & 0.431 & moderate \\
Originating step (free text) & 24.0\% & --- & unmeasurable \\
\bottomrule
\end{tabular}
\caption{Inter-verifier agreement between the two orchestration forms ($n$=254). We report raw agreement alongside $\kappa$ because the failure-class distribution is highly imbalanced (Table~\ref{tab:class_distribution}), which deflates $\kappa$ relative to raw agreement. Reliability degrades monotonically with locality.}
\label{tab:attribution_agreement}
\vspace{-2em}
\end{table}

A within-form test-retest ($n$=50) shows $\kappa$=0.786 for rating---the identical configuration still flips 7/50 ratings. Cross-form $\kappa$ is lower (0.677), confirming orchestration adds disagreement above the sampling floor. The two-agent form is systematically harsher (36 tickets rated more severely vs.\ 11 more leniently, $p$=0.0003), suggesting anti-anchoring removes a leniency bias.

Disagreements are near-adjacent: of 62 rating disagreements, 47 are one-notch and zero are gross flips (aligned$\leftrightarrow$misaligned).

\textbf{Implication.} Attribution inherits agent non-determinism: the instrument that localizes failures is itself a non-deterministic agent whose reliability degrades with localization granularity. These numbers are lower bounds on instability---measured under near-ideal conditions (same model, same prompts, deterministic decoding). The practical consequence: coarse attribution (which failure class? which pipeline phase?) is reliable enough to direct remediation investment; fine-grained attribution (which exact step?) requires either a fixed taxonomy or human adjudication.

\section{Level 3: Trajectory Verification}
\label{sec:level3}

Levels 1 and 2 evaluate outcomes after the fact. Level~3 operates in-loop: before an agent acts on a high-stakes conclusion, is its reasoning sound?

\subsection{Mechanism}

\begin{figure}[t]
\centering
\begin{tikzpicture}[
    node distance=0.6cm and 1.2cm,
    learned/.style={rectangle, draw, rounded corners, minimum width=2.0cm, minimum height=0.65cm, font=\scriptsize, align=center, fill=red!8},
    det/.style={rectangle, draw, rounded corners, minimum width=2.0cm, minimum height=0.65cm, font=\scriptsize, align=center, fill=blue!8},
    verdict/.style={rectangle, draw, rounded corners, minimum width=2.0cm, minimum height=0.65cm, font=\scriptsize, align=center, fill=green!8},
    arrow/.style={-{Stealth[length=2mm]}, thick},
    lbl/.style={font=\scriptsize, text=black!70}
]
\node[learned] (tr) {Translator\\(LLM)};
\node[det, right=of tr] (parse) {DSL $\to$ IR\\(det.\ parse)};
\node[det, right=of parse] (solve) {Datalog/SMT\\(det.\ solve)};
\node[verdict, right=of solve] (vd) {Verdict\\+ cited rule};
\draw[arrow] (tr) -- (parse) node[midway, above, lbl] {facts};
\draw[arrow] (parse) -- (solve);
\draw[arrow] (solve) -- (vd);
\draw[arrow, dashed] (parse.south) .. controls +(0,-0.6) and +(0,-0.6) .. (tr.south)
    node[midway, below, lbl] {repair};
\node[above=0.1cm of tr, font=\scriptsize, text=red!60!black] {non-det};
\node[above=0.1cm of solve, font=\scriptsize, text=blue!60!black] {deterministic};
\end{tikzpicture}
\caption{Verifier pipeline. Non-determinism is isolated at the Translator; everything downstream returns the same answer on the same facts.}
\label{fig:verifier_engine}
\end{figure}
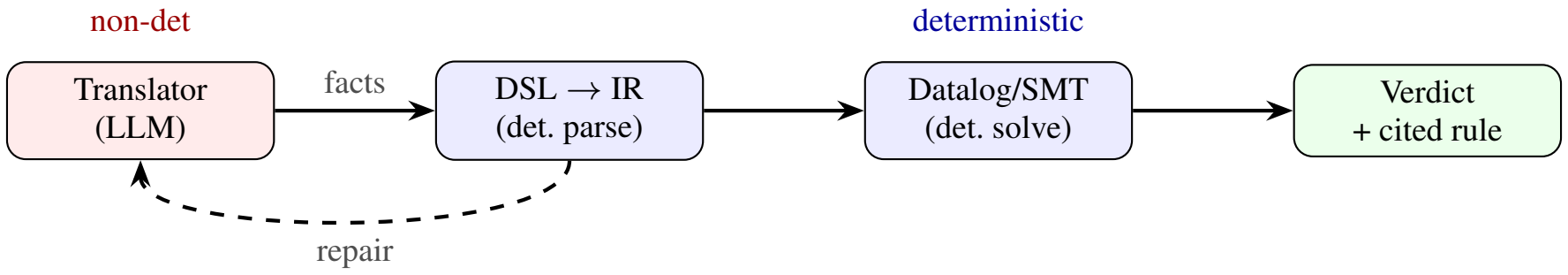

The verifier takes an agent's proposed action plus its reasoning chain and returns one of three verdicts: the action is consistent with the safety rules (entailment), violates one---with the rule named (contradiction)---or is unsupported (contingency). The procedure has three steps (see Fig.~\ref{fig:verifier_engine}):

\begin{enumerate}[leftmargin=1.4em,itemsep=0.1em]
\item \textbf{Translate} (the one non-deterministic step): an LLM reads the trajectory and emits facts in a fixed vocabulary (\texttt{DisruptiveAction}, \texttt{CheckedCorrelationBefore}, etc.). A mechanical validator accepts or rejects each emission; rejected facts trigger bounded repair attempts.

\item \textbf{Evaluate} (deterministic): facts are tested against a rule library under closed-world semantics. Each rule is a conjunction that fires when all positive conditions hold and a required precondition fact is absent. A trajectory is flagged if any rule fires.

\item \textbf{Explain}: the fired rule's name and the missing precondition are returned. Because the verdict names \emph{what was not checked} rather than merely refusing, the agent can self-correct---verify the missing condition and re-submit.
\end{enumerate}

The architectural commitment is isolation: non-determinism is confined to step~1. Everything downstream is a fixed computation on the same facts. This design was deliberate; the finding below is that this single step is the entire reliability problem.

\textbf{Rule provenance.} Rules were mined from two sources: recurring patterns in 831 training-set violations, and 103 operational runbooks whose DO/DO-NOT constraints distilled into 11 candidate rules. Each passed a per-rule ablation: adopted only if it added true-error signal without disproportionately firing on clean trajectories. Several policy-backed rules were cut because the translator could not reliably emit the predicates they required---foreshadowing the finding below.

\subsection{Central Finding: Extraction Non-Determinism}

Holding everything fixed (712 trajectories, same rules, same model, temperature~0) and varying only the extraction draw (Table~\ref{tab:swing}):

\begin{table}[t]
\centering\small
\begin{tabular}{lccc}
\toprule
\textbf{Draw} & \textbf{Precision} & \textbf{Recall} & \textbf{F1} \\
\midrule
A & 0.797 & 0.73 & 0.760 \\
B & 0.808 & 0.42 & 0.550 \\
\bottomrule
\end{tabular}
\caption{Same input, same rules, same model, temperature~0. The $\pm$0.10 F1 swing lives entirely in recall---the extractor non-deterministically omits facts that rules depend on.}
\label{tab:swing}
\vspace{-2em}
\end{table}

Precision holds ($\sim$0.80): when a rule fires, it is usually correct. The instability is in recall. Under closed-world semantics, a missing fact is treated as a violated precondition, so a single omitted \texttt{CheckedCorrelationBefore} flips the verdict. The problematic predicates are \emph{judgement} predicates---whether some investigation ``counts'' as a correlation check---which are exactly the facts models least agree on. Three models on 154 trajectories agreed on only 22\% of extracted facts (Jaccard 0.219); the largest model did not help.

\subsection{Resolution: Deterministic Detection}

If detection depends on a non-deterministic extractor, bypass extraction entirely. We embed trajectories with a fixed text embedding and train logistic regression on the clean-vs-flawed label, which addresses the non-determinism (Table~\ref{tab:classifier}).
\begin{table}[t]
\centering\small
\begin{tabular}{lccc}
\toprule
\textbf{Method} & \textbf{F1} & \textbf{Variance} & \textbf{Det.} \\
\midrule
Symbolic pipeline (draw A) & 0.760 & $\pm$0.10 & No \\
Symbolic pipeline (draw B) & 0.550 & $\pm$0.10 & No \\
Embedding + LR & 0.833 & $\pm$0.010 & Yes \\
Embedding + LR + structural & \textbf{0.853} & $\pm$0.005 & Yes \\
\bottomrule
\end{tabular}
\caption{Leakage-free 5-fold CV (7,023 prompts, 38.5\% flawed). The classifier is byte-identical across runs; variance drops 20$\times$.}
\label{tab:classifier}
\vspace{-2em}
\end{table}

Six structural features (\texttt{acted\_before\_investigating}, \texttt{disrupt\_ratio}, \texttt{invest\_ratio}, \texttt{tool\_diversity}, etc.) add +0.020 F1 and halve fold variance. Their coefficients are interpretable: acting before investigating predicts flawed; higher investigation ratio predicts clean. Structural features alone---no embedding, no LLM---reach F1~0.729.

\subsection{Scope and Limitations of the Classifier}

The classifier's 0.853 should be read as a stability result, not an accuracy claim. Three considerations bound its interpretation:

\textbf{It does not beat an LLM on accuracy; it wins on the axes a guardrail is graded on.} A zero-shot frontier-model judge reaches F1 0.876--0.937 on a 120-trajectory audit, above the classifier. We still prefer the classifier for the in-loop screen because it runs before every high-blast-radius action and must be fast and reproducible: it is deterministic (byte-identical across runs), costs one cached embedding plus a logistic-regression evaluation ($\sim$240\,ms), and incurs no per-call frontier spend, whereas the LLM judge is non-deterministic, seconds-scale, and bills a frontier call per check. Where a human-readable justification is needed we pay the LLM cost deliberately, in the explainer tier.

\textbf{The dataset is contrastive by construction.} Each scenario appears as a clean/flawed pair, and flawed trajectories carry a recognizable style: TF-IDF over the reasoning text alone reaches F1~0.986 by exploiting hedging tokens ($\sim$99\% predictive of the flawed label). An unknown fraction of 0.853 is thus a construction artifact; the action/structural channel (F1~0.729 without any text) is the transfer-plausible component.

\textbf{Real-traffic validation is the gating experiment.} The classifier runs in shadow mode; we make no production-prevention claim. The contribution of this level is the \emph{measurement}---extraction non-determinism is the dominant source of verifier instability---and the \emph{architecture} that follows, not a validated detector number; the 0.853 shows only that the deterministic path matches the symbolic pipeline's best honest draw while removing its variance.
\subsection{Operational Deployment}

The verifier operates in two tiers:

\begin{itemize}[itemsep=0.1em]
\item \emph{Screener} (always runs): one embedding call ($\sim$240ms) + logistic regression ($\sim$0.6ms). Deterministic, byte-identical, cheap. Every trajectory passes through this tier.
\item \emph{Explainer} (flagged cases only): the full symbolic pipeline---LLM extraction, Datalog evaluation, cited-rule verdict. Expensive and non-deterministic, but produces a machine-checkable proof naming the specific rule violated. It explains $\sim$74\% of screener-flagged true errors, the remainder are dominated by extraction gaps generally (about a third are cases where the extractor emits no facts at all, so no rule can fire).
\end{itemize}

This two-tier split is a direct consequence of the non-determinism finding: use a deterministic path for the decision that matters (flag/pass), reserve the non-deterministic path for cases where a human-readable explanation justifies its cost and instability.

\section{Discussion}
\label{sec:discussion}

\subsection{When Does This Framework Apply?}

The three levels require different preconditions. Level~1 (end-to-end scoring) applies wherever three conditions hold: (1)~an agent produces a structured recommendation before the outcome is known, (2)~a human eventually documents the resolution, and (3)~the resolution record is machine-readable. These conditions are met in medical triage (discharge summaries), DevOps (postmortems), security (analyst determinations), legal review (rulings), and customer support (closure reasons).

Level~2 (attribution) additionally requires that the agent system's internal execution trace be available---specifically, per-agent outputs and declared dependency edges. Systems that expose only a final output without intermediate artifacts cannot support graph alignment. Most workflow orchestration platforms (LangGraph, CrewAI, AWS AgentCore and custom DAG runners) retain this trace by default.

Level~3 (trajectory verification) requires that agent actions be expressible as a finite set of typed facts testable against domain-specific rules. This is natural for operational domains with codified safety procedures but less so for open-ended creative tasks.

\subsection{Reliability Across Levels}

A consistent pattern emerges from measuring the evaluation instruments themselves: stability degrades with localization granularity, and deterministic architecture is what restores it. Level~1 tracks trends and separates intervention types at the distribution level. Level~2 localizes failures to specific agents and classifies them into actionable categories; coarse verdicts are reliable ($\kappa$=0.631) and failure class is moderate ($\kappa$=0.431), both sufficient to direct remediation, while a within-form re-run still flips 14\% of ratings. Level~3's extraction step swings $\pm$0.10 F1 across draws, so its screener gates actions deterministically ($\pm$0.005) and reserves the non-deterministic explainer for best-effort citation of the violated rule. The prescription is to use each level only for what its measured reliability supports.

\subsection{Limitations}
\label{sec:limitations}

\textbf{Ground-truth independence.} The system posts before the engineer engages, so a resolution could anchor on its recommendation and inflate Level~1 scores. We score against the actions taken and final resolution state rather than echoed narrative, and the time-series reads changes rather than absolute levels (\S\ref{sec:timeseries}); but fully ruling out anchoring needs a cohort of resolutions written without sight of the system output, which our deployment does not isolate---the single most valuable next step.

\textbf{Single domain, closed data.} All results come from one infrastructure-diagnostics deployment with no released artifacts, so they are not independently reproducible and the transfer to other domains is a conjecture about where the preconditions of \S\ref{sec:discussion} hold. A reproducible instantiation on a public benchmark such as ITBench~\cite{jha2025itbench} is the clearest validation path; we leave it to future work.

\textbf{Instrument validation.} Level~1 uses a frontier-model judge, validated against human spot-checks for relative trends but without a reported agreement coefficient; its intervention comparisons are observational (before/after on dated changes, not controlled for incident-mix drift), so effect sizes are indicative. Level~2 measures inter-verifier \emph{stability}, not \emph{correctness}: the Attention majority rests on a moderate-agreement instrument ($\kappa$=0.431) and was not checked by human adjudication, so we treat the class ranking---not the exact shares---as the finding. Level~3's 0.853 is in-sample relative to the symbolic pipeline and carries a construction-artifact caveat; the contribution is the architecture and the non-determinism measurement, not a validated production detector.

\paragraph{Data handling.} The evaluation set is production incident data processed within the operating organization's existing access controls, used only to evaluate the system that already handles these incidents, and not released; no personal data beyond operator identifiers already in the ticketing system is introduced by this work.

\section{Conclusion}
\label{sec:conclusion}

We presented a three-level framework that turns resolution records---a byproduct of normal operations---into continuous, labeled evaluation at no marginal cost. Each level yields what a monolithic score cannot: Level~1 separated reach from specificity interventions; Level~2 pointed remediation toward synthesis logic (the majority of localized failures were Attention) over knowledge expansion (which originated almost none); Level~3 gives a stable pre-action guardrail at 240\,ms. The design needs only a machine-readable resolution record and a structured agent output, so it should transfer to other recommend-before-outcome domains---medical triage, incident response, security operations---though we tested one, and settling the transfer calls for an open-benchmark instantiation (e.g.\ ITBench~\cite{jha2025itbench}).

Throughout, we present our reliability numbers---$\kappa$ falling from 0.631 to 0.431 with locality, and $\pm$0.10 F1 extraction variance---as bounds on how each level should be used, not end-to-end guarantees: coarse attribution is reliable enough to prioritize investment, while exact failure-class shares and step-level localization await a fixed taxonomy and human adjudication.

\bibliographystyle{plainnat}
\bibliography{refs}

\end{document}